\documentclass[preprint,12pt]{elsarticle}

\usepackage{amssymb}
\usepackage{amsmath}
\usepackage{graphicx}
\usepackage{booktabs}
\usepackage{array}
\usepackage{subcaption}
\usepackage{algorithm}
\usepackage{algpseudocode}
\usepackage{enumitem}
\usepackage[hidelinks]{hyperref}
\usepackage{xurl}

\journal{Aerospace Science and Technology}

\begin{document}

\begin{frontmatter}

\title{Learning the robust optimum: a single-loop Bayesian framework for multidisciplinary design optimization under uncertainty\tnoteref{t1}}
\tnotetext[t1]{This article is an extended version of paper ICAS2026\textunderscore0524, presented at the 35th Congress of the International Council of the Aeronautical Sciences (ICAS 2026), Sydney, Australia, 13--18 September 2026.}

\author[usyd]{Bingran Wang\corref{cor1}}
\ead{bingran.wang@sydney.edu.au}
\cortext[cor1]{Corresponding author.}

\author[hyu]{Dongjin Lee}
\author[hyu]{Gyeolhee Lee}

\affiliation[usyd]{organization={School of Aerospace, Mechanical and Mechatronics Engineering, The University of Sydney},
            city={Sydney},
            postcode={2006},
            state={NSW},
            country={Australia}}

\affiliation[hyu]{organization={Department of Automotive Engineering, Hanyang University},
            city={Seoul},
            postcode={04763},
            country={Republic of Korea}}

% \begin{graphicalabstract}
% \includegraphics[width=\linewidth]{figures/overview.pdf}
% \end{graphicalabstract}

\begin{abstract}
Modern aerospace system design increasingly relies on high-fidelity, multidisciplinary simulation models to assess performance and reliability. In early-stage conceptual design, however, these models are often subject to significant uncertainty arising from operating conditions, environmental variability, and modelling assumptions. Accounting for such uncertainties within multidisciplinary design optimization (MDO) frameworks remains challenging, as conventional multidisciplinary design optimization under uncertainty (MDOUU) approaches typically rely on nested, double-loop structures that incur prohibitive computational cost. This limitation restricts the practical use of MDOUU in aerospace system design, particularly when every model evaluation is computationally expensive.
This paper presents look-ahead Bayesian optimization under uncertainty (LA-BOUU): a single-loop Bayesian framework for low- to moderate-dimensional MDOUU problems. The approach builds a Gaussian process surrogate in the joint design--uncertainty space and reformulates MDOUU as a sequential learning problem. 
Uncertainty quantification and optimization are therefore combined to a single-loop process, and each iteration requires only one model evaluation.
The framework is evaluated on a scalable analytical benchmark and an aerostructural wing design problem.
Numerical results show that the proposed LA-BOUU method exhibits better performance than the existing methods for  low- to moderate-dimensional MDOUU problems under a limited computational budget.
\end{abstract}


\end{frontmatter}

\section{Introduction}
\label{sec:introduction}
Aerospace system design is inherently multidisciplinary, requiring the simultaneous consideration of aerodynamics, structures, propulsion, flight dynamics, controls, and mission performance. Strong couplings between these disciplines mean that design decisions made in one area can have significant and often non-intuitive impacts on others---e.g., a small wing-area change propagates through the trim/weight coupling and shifts propulsion sizing. To address this complexity, multidisciplinary design optimization (MDO) has emerged as a powerful framework for systematically exploring design trade-offs while accounting for interdisciplinary interactions. Over the past decade, MDO has been successfully applied to a wide range of aerospace systems, including conventional transport aircraft~\cite{kenway2014multipoint, leifsson2013multidisciplinary, ma2022multidisciplinary}, supersonic aircraft~\cite{seraj2025minimum, choi2009two}, electric vertical take-off and landing (eVTOL) aircraft and their proprotors~\cite{ruh2026system, shahjahan2024optimisation}, compliant airfoil structures under aerodynamic loads~\cite{wang2026aerodynamics}, spacecraft~\cite{balesdent2012survey}, satellites~\cite{isaji2022multidisciplinary}, and wind turbines~\cite{ning2014understanding, mangano2025wind}. These applications have enabled more efficient and higher-performance designs than traditional sequential single-discipline approaches that fix one discipline before optimizing the others. %[DL] split 6-line sentence for readability. 

Despite these successes, most existing MDO formulations remain deterministic, implicitly assuming that model inputs, operating conditions, and system parameters are known with certainty. In practice, aerospace systems are subject to significant sources of uncertainty arising from atmospheric variability, mission and operational conditions, manufacturing tolerances, material properties, and modeling assumptions. Ignoring these uncertainties during the design process can lead to designs that are overly conservative or, more critically, designs that fail to meet performance or safety requirements once deployed. Incorporating uncertainty directly into the optimization process leads to multidisciplinary design optimization under uncertainty (MDOUU), which enables designers to explicitly balance performance, robustness, and reliability.

The potential benefits of MDOUU for aerospace system design have been demonstrated in several recent studies~\cite{jaeger2013aircraft, lim2023sizing, wang2025large, wang2024graph}. For example, in an eVTOL aircraft design problem~\cite{wang2025large}, MDOUU was shown to reduce overall vehicle weight by more than 10\% compared with safety-factor-based deterministic MDO, highlighting the substantial performance gains that can be achieved when design objectives explicitly account for uncertainty instead of masking it with ad-hoc safety factors. These results underscore the importance of MDOUU as a design paradigm for emerging aerospace systems, where tight performance margins and stringent certification requirements make robustness and reliability critical~\cite{meng2022multidisciplinary}.

However, despite its conceptual appeal and demonstrated benefits, the practical adoption of MDOUU remains severely limited by the computational cost. Classical MDOUU formulations typically employ a double-loop structure, in which an outer optimization loop updates the design variables while an inner loop performs uncertainty quantification (UQ) to estimate a risk measure---mean, variance, quantile, or probability of failure. This nested structure leads to a significant growth in computational expense, making it prohibitively expensive when high-fidelity multidisciplinary models are used. Back in 2002, a NASA report~\cite{zang2002needs} identified the lack of efficient computational methods as a major barrier to the practical adoption of MDOUU in real-world aerospace system design problems. Unfortunately, this challenge remains unresolved for high-fidelity MDOUU.

To tackle this challenge, recent research has proposed several strategies to accelerate the UQ loop within MDOUU. These include adaptive sampling~\cite{ng2016monte, bedonian2025robust}, multi-fidelity methods~\cite{hyun2026robust, peng2023multi}, and computational graph transformation methods~\cite{wang2024accelerating, wang2024graphpartial}. These approaches can significantly reduce the cost of UQ evaluations in each optimization iteration; however, they continue to operate within the traditional double-loop MDOUU, where a full or partial UQ analysis must be performed at every optimization iteration. As a result, the inner UQ loop remains the dominant contributor to computational cost and continues to limit the scalability of MDOUU to high-fidelity aerospace design problems.

Another related line of research seeks to reduce computational cost through surrogate-based optimization under uncertainty (OUU)~\cite{thapa2022surrogate, rumpfkeil2013optimizations, ma2026two, beland2017bayesian}. In these approaches, surrogate models are constructed to approximate the system response, and adaptive sampling strategies are employed to improve surrogate accuracy throughout the design--uncertainty space. Active learning has likewise been used to reduce the cost of deterministic aerodynamic shape optimization~\cite{chen2026accelerating, liu2025aerodynamic}. While effective for reducing the cost of model evaluations, these adaptive sampling strategies mostly aim to improve the accuracy of the surrogate model rather than directly improving knowledge of the robust optimum. As a result, computational resources may be spent refining regions of the design space that have little influence on the final design decision.

These observations highlight a critical gap in the current literature: the absence of a practical framework that integrates UQ and optimization into a single-loop process. Such a framework would avoid repeated inner-loop UQ analyses and instead make robust design decisions using stochastic information gathered progressively throughout the optimization process. Addressing this challenge is particularly important for early-stage aerospace design, where computational budgets are limited and rapid exploration of the design space is essential.

\begin{figure}[t]
    \centering
    \includegraphics[width=1.0\linewidth]{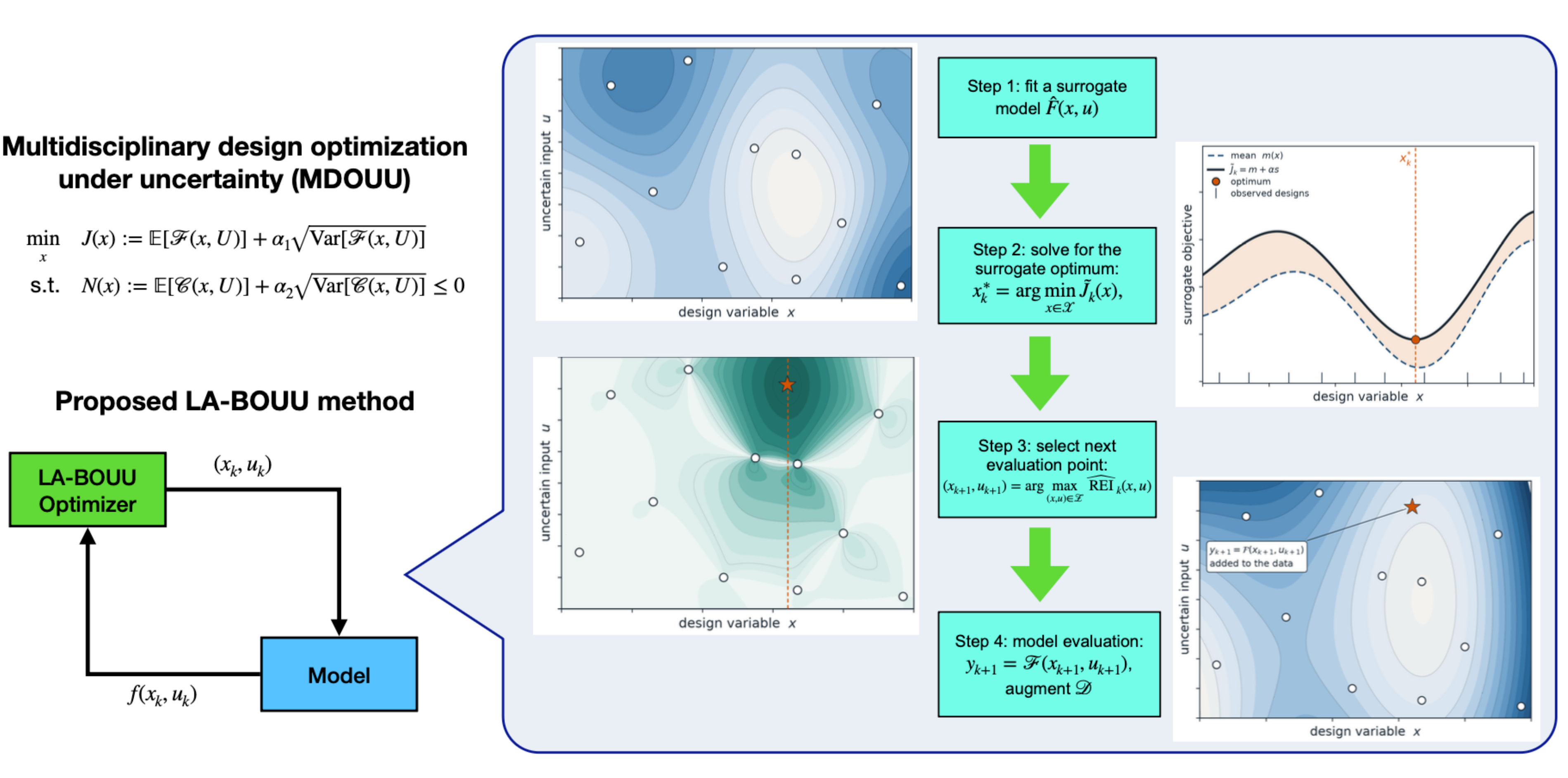}
        \caption{Overview of the proposed LA-BOUU method.}
    \label{fig:overview}
\end{figure}

Motivated by this need, this paper presents a single-loop stochastic optimization framework for MDOUU. The proposed approach reformulates the MDOUU problem as a sequential learning task by constructing a probabilistic surrogate model over the combined design--uncertainty space. Rather than performing repeated high-fidelity uncertainty propagation at each optimization iteration, the robust objective is estimated directly from the surrogate model. At each iteration, the surrogate-based MDOUU problem is solved to identify the current robust optimum, and a Bayesian acquisition function is employed to select the next model evaluation in the joint design--uncertainty space. 
Unlike conventional surrogate-based OUU methods that primarily seek to improve global surrogate accuracy, the proposed acquisition strategy directly targets uncertainty in the robust optimum, and selects the design and the uncertain input jointly by their expected effect on the robust optimum. 
We refer to the proposed method as look-ahead Bayesian optimization
under uncertainty (LA-BOUU), following the terminology of Beland and Nair~\cite{beland2017bayesian}.
By integrating UQ and optimization within a unified sequential learning framework, the proposed method eliminates the need for repeated inner-loop UQ analyses and substantially reduces the number of expensive model evaluations required to identify robust optimal designs. An overview of the proposed LA-BOUU method is illustrated in Fig.~\ref{fig:overview}.

The remainder of this paper is organized as follows. Section~\ref{sec:background} reviews the MDOUU formulation and the conventional double-loop solution strategy. Section~\ref{sec:methodology} presents the proposed LA-BOUU method. Section~\ref{sec:results} reports numerical results on an analytical benchmark and an aerostructural wing design problem, and Section~\ref{sec:conclusion} concludes the paper.

\section{Background}
\label{sec:background}
\begin{figure}[t]
    \centering
    \includegraphics[width=1.0\linewidth]{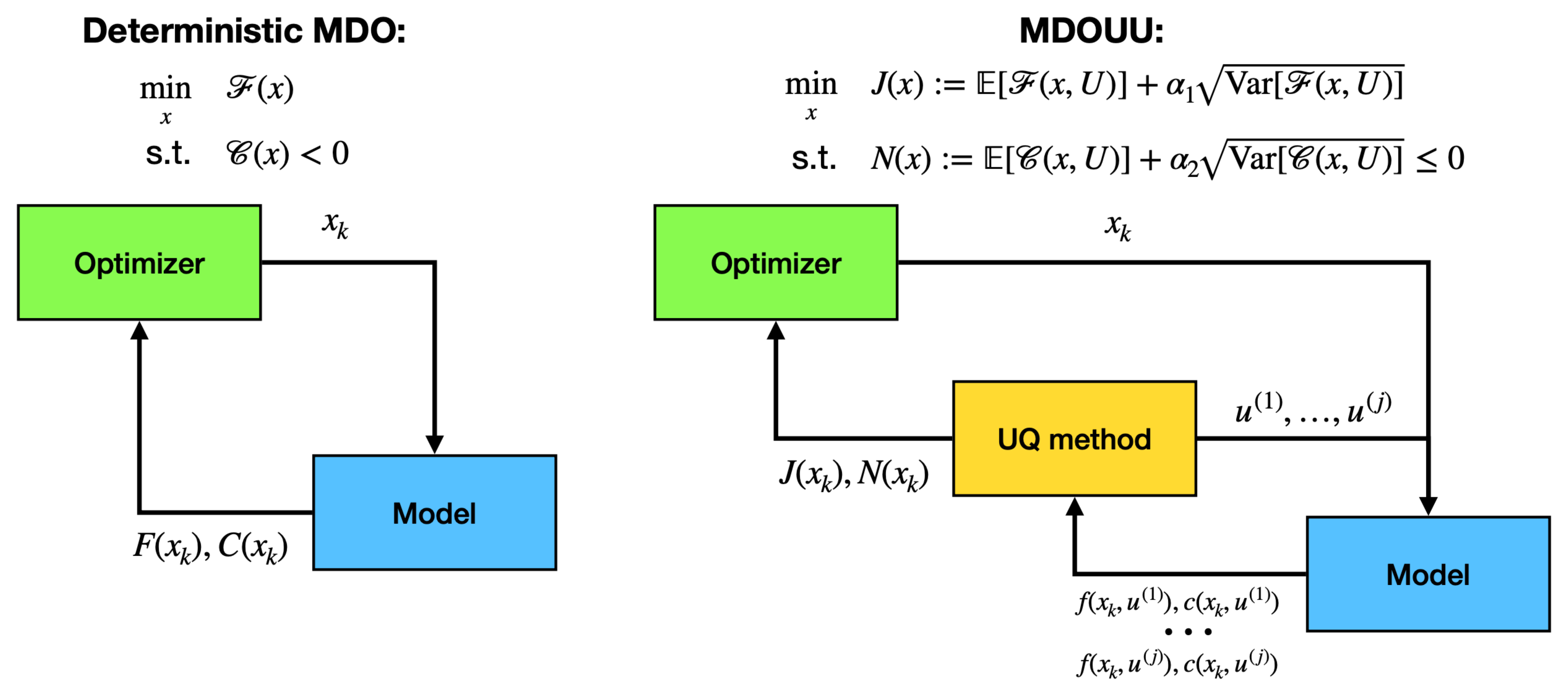}
    \caption{Conventional computational frameworks for solving MDO and MDOUU problems.}
    \label{fig:MDO_vs_MDOUU}
\end{figure}

We begin by considering a deterministic \textit{multidisciplinary design optimization} (MDO) problem formulated using the \textit{multidisciplinary feasible} (MDF) architecture~\cite{cramer1994problem}:
\begin{equation}
\begin{aligned}
\min_{x} \quad & \mathcal{F}(x) \\
\text{subject to} \quad & \mathcal{C}(x) \le 0,
\end{aligned}
\label{eqn:mdo}
\end{equation}
where $x \in \mathbb{R}^{n_x}$ denotes the vector of design variables, $\mathcal{F}(x)$ is the objective function, and $\mathcal{C}(x)$ represents a vector of inequality constraints. In the MDF architecture, disciplinary couplings are resolved internally at each function evaluation, such that the optimizer operates only on the design variables.
The deterministic formulation in Eq.~\eqref{eqn:mdo} can be extended to account for uncertainty in system inputs and parameters, leading to \textit{multidisciplinary design optimization under uncertainty (MDOUU)}. Let $\Omega$ denote the sample space. We define $u \in \mathbb{R}^{n_u}$ as a realization of the random vector $U:\Omega \rightarrow \mathbb{R}^{n_u}$ with joint probability density $\rho(u)$. A commonly used robust design optimization (RDO) formulation expresses the objective and constraints in terms of statistical moments:
\begin{equation}
\begin{aligned}
\min_{x} \quad &
\mathbb{E}[\mathcal{F}(x,U)]
+
\alpha_1
\sqrt{
\mathrm{Var}[\mathcal{F}(x,U)]
} \\
\text{subject to} \quad &
\mathbb{E}[\mathcal{C}(x,U)]
+
\alpha_2
\sqrt{
\mathrm{Var}[\mathcal{C}(x,U)]
} \leq 0
\end{aligned}
\label{eqn:mdouu}
\end{equation}
where $\mathbb{E}[\cdot]$ and $\mathrm{Var}[\cdot]$ denote the expectation and variance operators, respectively. The coefficients $\alpha_1\in\mathbb{R}_{\geq 0}$ and $\alpha_2\in\mathbb{R}_{\geq 0}$ control the trade-off between nominal performance and robustness in the objective and constraints. Alternative formulations are also widely used, such as reliability-based design optimization (RBDO), in which the probability of constraint satisfaction is required to exceed a prescribed threshold. 

In the remainder of this work, we focus on the robust objective in Eq.~\eqref{eqn:mdouu}; the proposed framework extends naturally to robust constraints.
Solving Eq.~\eqref{eqn:mdouu} typically requires a \textit{double-loop computational structure}. At each outer optimization iteration, a forward \textit{uncertainty quantification (UQ)} problem must be solved to evaluate the statistical quantities in the objective and constraints. In practice, the inner loop is implemented using sampling- or quadrature-based methods, such as Monte Carlo simulation and polynomial chaos expansion~\cite{xiu2002wiener, lee2020practical}. Even when surrogates are used inside the UQ loop, the nested structure still demands $\mathcal{O}(10^2-10^4)$ high-fidelity calls per outer iteration, which becomes prohibitive for expensive multidisciplinary analyses. The computational cost therefore grows rapidly with the dimension of the uncertainty space and can become prohibitive when expensive multidisciplinary analyses are required.
A schematic comparison between computational frameworks for deterministic MDO and MDOUU is shown in Fig.~\ref{fig:MDO_vs_MDOUU}. 

% Deterministic MDO requires only one system analysis per optimization iteration, whereas MDOUU requires repeated analyses within the inner UQ loop; this nested structure is the dominant source of computational expense. These limitations motivate surrogate-based and single-loop alternatives that avoid repeated high-fidelity UQ at every design iterate while preserving robustness considerations.

\section{Methodology}
\label{sec:methodology}

\subsection{Problem formulation and overview}
\label{subsec:problem_formulation}

We consider an unconstrained MDOUU problem of Eq.~\eqref{eqn:mdouu}, which minimizes the robust objective
\begin{equation}
J(x) =
\mathbb{E}\!\left[\mathcal{F}(x,U)\right]
+
\alpha
\sqrt{
\mathrm{Var}\!\left[\mathcal{F}(x,U)\right]
},
\label{eq:robust_objective}
\end{equation}
where $x\in\mathcal{X}\subset\mathbb{R}^{n_x}$ are the vector of design variables in a bounded box domain~$\mathcal{X}$, $U$ is the random vector of uncertain inputs with support $\mathcal{U}\subset\mathbb{R}^{n_u}$ and density $\rho(u)$, and $\alpha\ge 0$ is a robustness weight.

\begin{figure}[!tbp]
  \centering
  \includegraphics[width=0.85\linewidth]{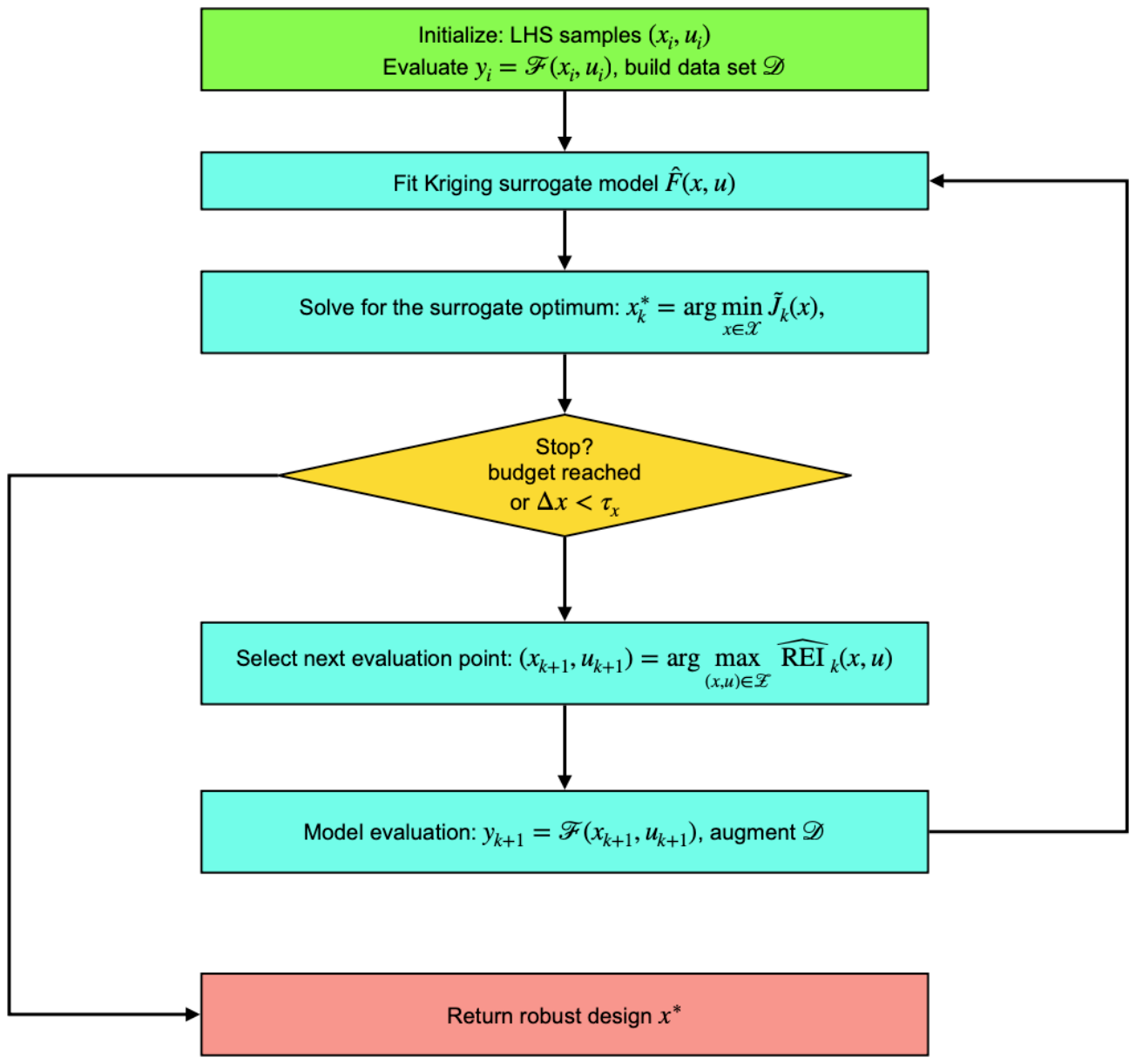}
  \caption{Overview of the proposed  LA-BOUU method.}
  \label{fig:framework_flow}
\end{figure}

A double-loop method evaluates $J$ at every optimization iteration by propagating $U$ through the multidisciplinary model. The proposed framework instead learns $\mathcal{F}$ in the joint space
\begin{equation}
z := (x,u) \in \mathcal{Z} := \mathcal{X}\times\mathcal{U} \subset \mathbb{R}^{n_x+n_u}
\label{eq:joint_space}
\end{equation}
from a growing dataset $\mathcal{D}_k=\{(z_i,y_i)\}_{i=1}^{N_k}$, where $y_i=\mathcal{F}(x_i,u_i)$,  and performs optimization under uncertainty (OUU) on the surrogate only. Each iteration performs four steps (Fig.~\ref{fig:framework_flow} and Algorithm~\ref{alg:single_loop_bo_ouu}):
\begin{enumerate}[label=\textbf{Step \arabic*:}, leftmargin=*]
  \item \textbf{Surrogate update.} Fit a Gaussian process (GP) to $\mathcal{D}_k$.
  \item \textbf{Surrogate OUU.} Minimize the surrogate estimate of $J$ to obtain the current robust optimum $x_k^*$ and its value $v_k$ (Section~\ref{subsec:surrogate}).
  \item \textbf{Next-point selection.} Select the joint point $z_{k+1}=(x_{k+1},u_{k+1})$ whose observation is expected to most reduce $v_k$ (Section~\ref{subsec:acquisition}).
  \item \textbf{Evaluation.} Evaluate $y_{k+1}=\mathcal{F}(x_{k+1},u_{k+1})$ and add it to the dataset.
\end{enumerate}
Each iteration costs only one model evaluation, and UQ and design optimization share the same data.

\subsection{Surrogate model and robust objective estimate}
\label{subsec:surrogate}
\label{subsec:robust_opt}

A GP~\cite{rasmussen2006gaussian} is fitted to $\mathcal{D}_k$ over the joint space $\mathcal{Z}$. At any $z$, it gives a Gaussian predictive distribution $\mathcal{N}\big(\mu_k(z),\sigma_k^2(z)\big)$, whose mean approximates $\mathcal{F}$ and whose variance measures the epistemic uncertainty. We use an anisotropic squared-exponential kernel. Its length scales are set from the spread of the training inputs in each coordinate rather than by maximizing the marginal likelihood, because the acquisition in Section~\ref{subsec:acquisition} refits the surrogate many times per iteration; a refit then costs one Cholesky factorization. Any probabilistic surrogate with a differentiable mean can be substituted.
%, such as KPLSK~\cite{bouhlel2016improving}, 

For a fixed design, $\mathcal{F}(x,U)$ is generally non-Gaussian, so $J$ has no closed form in terms of $\mu_k$ and $\sigma_k$. It is estimated by propagating the posterior mean through Eq.~\eqref{eq:robust_objective},
\begin{equation}
\begin{gathered}
\tilde{J}_k(x) = m_k(x) + \alpha\, s_k(x),\\
m_k(x)=\sum_{j=1}^{N_u} w_j\,\mu_k(x,u_j),
\qquad
s_k^2(x)=\sum_{j=1}^{N_u} w_j\,\mu_k(x,u_j)^2 - m_k(x)^2,
\end{gathered}
\label{eq:surrogate_robust_objective}
\end{equation}
with nodes and weights $\{(u_j,w_j)\}_{j=1}^{N_u}$ matched to $\rho(u)$. Epistemic uncertainty $\sigma_k$ is not included in $\tilde{J}_k$; it enters through the acquisition. 
For a 1D uncertain input, Gauss quadrature nodes are used. Otherwise, $N_u$ Monte Carlo samples are drawn once and reused throughout the run. These common random numbers make $\tilde{J}_k$ a deterministic, smooth function of $x$, so that changes in $\tilde{J}$ between iterations, or between the current and a fantasized surrogate, reflect the data rather than resampling noise.

The current estimate of the robust optimum is
\begin{equation}
x_k^* = \arg\min_{x\in\mathcal{X}} \tilde{J}_k(x),
\qquad
v_k := \tilde{J}_k(x_k^*),
\label{eq:surrogate_robust_optimum}
\end{equation}
computed using a quasi-Newton method with the exact gradient of $\tilde{J}_k$, obtained from the closed-form gradient of $\mu_k$. The search starts from an anchor design $x_a$ and $R-1$ random designs. By default, $x_a=x_{k-1}^*$. The pair $(x_k^*,v_k)$ is the current belief about the robust optimum. The next step is to decide on the next model evaluation point so that this belief improves as much as possible.

\subsection{Selecting the next evaluation point}
\label{subsec:acquisition}

\subsubsection{Selecting the next evaluation point in conventional Bayesian optimization}

Consider first a deterministic problem $\min_{x}f(x)$ with an expensive objective $f$. Bayesian optimization~\cite{jones1998efficient, shahriari2016taking} fits a GP to the observations $\{(x_i,f(x_i))\}$ and chooses the next evaluation by maximizing an acquisition function that measures the value of observing $f$ at a candidate $x$. The most widely used acquisition function is expected improvement (EI)~\cite{jones1998efficient}. Let $f_{\min}=\min_i f(x_i)$ be the best observed value and $Y\sim\mathcal{N}\big(\mu_k(x),\sigma_k^2(x)\big)$ the predicted outcome at $x$. Then
\begin{equation}
\begin{aligned}
\mathrm{EI}_k(x)&=\mathbb{E}\big[\max(f_{\min}-Y,\,0)\big]
=\big(f_{\min}-\mu_k(x)\big)\,\Phi(\gamma)+\sigma_k(x)\,\phi(\gamma),\\
\gamma&=\frac{f_{\min}-\mu_k(x)}{\sigma_k(x)},
\end{aligned}
\label{eq:ei_standard}
\end{equation}
where $\Phi$ and $\phi$ are the standard normal distribution and density functions, and $x_{k+1}=\arg\max_x\mathrm{EI}_k(x)$. The EI criterion is large where the predicted value is low (exploitation) or the prediction is uncertain (exploration). It measures improvement against the best \emph{observed} value, which is meaningful because each observation is a value of the objective itself.

The knowledge gradient (KG)~\cite{frazier2008knowledge, scott2011correlated} measures the improvement of the \emph{posterior} optimum instead,
\begin{equation}
\mathrm{KG}_k(x)=\min_{x'}\mu_k(x')-\mathbb{E}\Big[\min_{x'}\mu_{k+1}\big(x';\,x,Y\big)\Big],
\label{eq:kg_standard}
\end{equation}
where $\mu_{k+1}(\cdot\,;x,Y)$ is the posterior mean after the outcome $Y$ at $x$ is added to the data. The KG criterion does not require the best design to have been observed, which makes it suitable when observations are only indirect information about the objective.

% \subsubsection{Why standard acquisition does not transfer to MDOUU}

% In MDOUU/OUU problems, three differences make Eq.~\eqref{eq:ei_standard} inappropriate for choosing the next sample.
% \begin{enumerate}[label=(\roman*), leftmargin=*]
%   \item \textbf{The objective is never observed.} Each evaluation returns $\mathcal{F}(x,u)$ at one realization of the uncertain inputs, not $J(x)$. The best observed response $\min_i y_i$ is usually obtained at a favourable realization of $u$ and says little about the robust optimum.
%   \item \textbf{The uncertain inputs must also be chosen.} Applying EI to $\mathcal{F}$ in $\mathcal{Z}$ favours values of $u$ that yield low responses, whereas $J$ depends on the whole distribution of $\mathcal{F}(x,U)$, including unfavourable realizations that determine its spread.
%   \item \textbf{One sample informs many designs.} Through the GP correlation, an observation at $(x,u)$ changes the predicted response at nearby designs and at other values of $u$, and thereby both the mean and the standard deviation terms of $\tilde{J}_k$ near $x$.
% \end{enumerate}
% A sample should therefore be judged by its effect on the estimated robust optimum, not by its own predicted response.

\subsubsection{Expected improvement of the robust optimum}

Following the knowledge-gradient idea, we define the value of a joint sample $z=(x,u)$ as the expected reduction of the estimated robust optimum after observing $\mathcal{F}$ at $z$:
\begin{equation}
\begin{aligned}
\mathrm{REI}_k(z)
&=
\mathbb{E}_{Y\sim\mathcal{N}(\mu_k(z),\,\sigma_k^2(z))}
\Big[
\max\big(v_k-v_{k+1}(z,Y),\,0\big)
\Big],\\
v_{k+1}(z,Y) &= \min_{x'\in\mathcal{X}}\tilde{J}\big(x';\,\mathcal{D}_k\cup\{(z,Y)\}\big),
\end{aligned}
\label{eq:robust_fantasy_acquisition}
\end{equation}
where $\tilde{J}(\cdot\,;\mathcal{D})$ is the surrogate robust objective of Eq.~\eqref{eq:surrogate_robust_objective} built from the dataset $\mathcal{D}$. We call $\mathrm{REI}_k$ the robust expected improvement. It differs from Eq.~\eqref{eq:kg_standard} in two respects. First, the optimum is that of the robust objective, which is a nonlinear functional of the surrogate, rather than of the posterior mean. Second, the candidate is a joint point, so the design and the uncertain input are selected together. Related sequential designs have targeted integrated or mean responses~\cite{williams2000sequential, janusevskis2013simultaneous, beland2017bayesian}. Equation~\eqref{eq:robust_fantasy_acquisition} applies the same principle to the mean--standard-deviation objective of Eq.~\eqref{eq:robust_objective}.% [DL] I spell out "Equaiton" at the start of a sentence. 

The criterion has a simple interpretation. To first order, we can write the change of the robust estimate at the current robust optimum caused by an outcome $Y$ at $z$ as $\tilde{J}(x_k^*;\mathcal{D}_k\cup\{(z,Y)\})-v_k\approx g_k(z)\,\big(Y-\mu_k(z)\big)$, where $g_k(z)$ is the sensitivity of the robust estimate at $x_k^*$ to the observed value at $z$. 
Evaluating the robust objective at $x_k^*$ only, as in the estimator below, and taking the expectation over $Y$ then gives
\begin{equation}
\mathrm{REI}_k(z)\approx\frac{1}{\sqrt{2\pi}}\,\big|g_k(z)\big|\,\sigma_k(z).
\label{eq:rei_interpretation}
\end{equation}
A point is therefore valuable when its outcome is uncertain ($\sigma_k(z)$ large) \emph{and} when that outcome would strongly change the estimated robust objective of the current best design. The second factor is what EI lacks. It is large for designs close to $x_k^*$ and for values of $u$ that influence the mean or the spread of $\mathcal{F}(x_k^*,U)$, regardless of whether the predicted response there is low.

\subsubsection{Estimation and selection}

Equation~\eqref{eq:robust_fantasy_acquisition}
has no closed form, because $v_{k+1}$ requires refitting the surrogate and re-solving Eq.~\eqref{eq:surrogate_robust_optimum} for every outcome $Y$. It is estimated by Monte Carlo sampling over fantasized outcomes, with two simplifications that keep its cost independent of the expensive model:
\begin{enumerate}[label=(\roman*), leftmargin=*]
  \item \textbf{Candidate screening.} A set of $N_c$ candidates are drawn in $\mathcal{Z}$ by Latin hypercube sampling (LHS), and the $K$ candidates with the largest $\mathrm{EI}_k$ on $\mathcal{F}$, Eq.~\eqref{eq:ei_standard} with a small margin $\xi$ subtracted from $f_{\min}$, are retained. Here, EI is used here only as an inexpensive filter that keeps points with low predicted response or large predictive uncertainty; the final choice among them is made by $\mathrm{REI}_k$.
  \item \textbf{Fantasy refits at a fixed design.} For each retained candidate $z$, $M$ fantasy outcomes $y^{(m)}$ are drawn from the predictive distribution at $z$. The surrogate is refitted on $\mathcal{D}_k^{(m)}=\mathcal{D}_k\cup\{(z,y^{(m)})\}$ with the same nodes $\{u_j\}$, and the fantasized robust objective is evaluated at the current optimal design, $v^{(m)}(z)=\tilde{J}\big(x_k^*;\,\mathcal{D}_k^{(m)}\big)$, instead of being re-minimized.
\end{enumerate}
The next evaluation point is then
\begin{equation}
\begin{aligned}
z_{k+1}&=(x_{k+1},u_{k+1})=\arg\max_{z}\;\widehat{\mathrm{REI}}_k(z),\\
\widehat{\mathrm{REI}}_k(z)&=\frac{1}{M}\sum_{m=1}^{M}\max\big(v_k - v^{(m)}(z),\,0\big).
\end{aligned}
\label{eq:acq_estimate}
\end{equation}
Because $\min_{x'}\tilde{J}(x';\mathcal{D}')\le\tilde{J}(x_k^*;\mathcal{D}')$ for any dataset $\mathcal{D}'$, the fixed-design improvement is a lower bound on the improvement in Eq.~\eqref{eq:robust_fantasy_acquisition} for each fantasy. It avoids an inner optimization per fantasy, and the common nodes $\{u_j\}$ ensure that differences between $v_k$ and $v^{(m)}$ reflect the fantasized observation rather than resampling noise. Each iteration costs $KM$ surrogate refits and $KMN_u$ surrogate predictions.

Table~\ref{tab:bo_vs_bouu} summarizes the differences between standard Bayesian optimization and the proposed selection.

\begin{table}[t]
\centering
\caption{Next-point selection in standard Bayesian optimization (BO) and in the proposed method.}
\label{tab:bo_vs_bouu}
\small
\begin{tabular}{@{}>{\raggedright\arraybackslash}p{3.0cm}>{\raggedright\arraybackslash}p{4.6cm}>{\raggedright\arraybackslash}p{5.4cm}@{}}
\toprule
 & Standard BO with EI & Proposed LA-BOUU \\
\midrule
Objective & $f(x)$ & $J(x)=\mathbb{E}[\mathcal{F}]+\alpha\sqrt{\mathrm{Var}[\mathcal{F}]}$ \\
Each evaluation returns & $f(x)$, a value of the objective & $\mathcal{F}(x,u)$, one realization; $J$ is never observed \\
Surrogate & GP over $\mathcal{X}$ & GP over $\mathcal{Z}=\mathcal{X}\times\mathcal{U}$ \\
Reference value & best observation $f_{\min}$ & estimated robust optimum $v_k=\min_x\tilde{J}_k(x)$ \\
Value of a sample & expected improvement of the sample over $f_{\min}$ & expected reduction of $v_k$ after the sample is added \\
Selected point & design $x_{k+1}$ & design and uncertain input $(x_{k+1},u_{k+1})$ \\
\bottomrule
\end{tabular}
\end{table}

% \subsection{Reference-anchored initialization and safeguards}
% \label{subsec:reference_anchored}

% In most design scenarios, a deterministic optimum $x_{\mathrm{ref}}$ at nominal values of the uncertain inputs is often available. When it is, we use it in three ways. (i) The $N_0$ initial samples evaluate $x_{\mathrm{ref}}$ at the nominal uncertainty and at the bounds of each uncertain input in turn; any remaining samples perturb $x_{\mathrm{ref}}$ by 2\% of the design range, paired with random $u$. (ii) The robust optimization is anchored at $x_a=x_{\mathrm{ref}}$, and a minimizer with $\|x_k^*-x_{\mathrm{ref}}\|_2>\Delta_{\mathrm{opt}}$ is replaced by $x_{\mathrm{ref}}$. (iii) An acquired design with $\|x_{k+1}-x_{\mathrm{ref}}\|_2>\Delta_{\mathrm{acq}}$ is pulled back to $\Pi_{\mathcal{X}}\big(x_{\mathrm{ref}}+\gamma\,(x_{k+1}-x_{\mathrm{ref}})\big)$, $0<\gamma<1$, where $\Pi_{\mathcal{X}}$ is the projection onto $\mathcal{X}$.

% These safeguards address penalty-dominated problems, in which a surrogate trained on few samples can predict spurious robust optima far from the data, where the failure penalty is not yet resolved. They keep the search where the surrogate is informed. The cost of $x_{\mathrm{ref}}$ is reported separately from the budget $N_{\max}$. Without a reference design, BOUU uses LHS initialization, $x_a=x_{k-1}^*$, and no trust region.

\subsection{Reference-anchored initialization and safeguards}
\label{subsec:reference_anchored}

In aerospace design, a deterministic optimum $x_{\mathrm{ref}}$ at nominal values of the uncertain inputs is often available. When it is, LA-BOUU uses it in three ways. (i) The $N_0$ initial samples evaluate $x_{\mathrm{ref}}$ at the nominal uncertainty and at the bounds of each uncertain input in turn; any remaining samples perturb $x_{\mathrm{ref}}$ by 2\% of the design range, paired with random $u$. (ii) The robust optimization is anchored at $x_a=x_{\mathrm{ref}}$, and a minimizer with $\|x_k^*-x_{\mathrm{ref}}\|_2>\Delta_{\mathrm{opt}}$ is replaced by $x_{\mathrm{ref}}$. (iii) An acquired design with $\|x_{k+1}-x_{\mathrm{ref}}\|_2>\Delta_{\mathrm{acq}}$ is pulled back to $\Pi_{\mathcal{X}}\big(x_{\mathrm{ref}}+\gamma\,(x_{k+1}-x_{\mathrm{ref}})\big)$, $0<\gamma<1$, where $\Pi_{\mathcal{X}}$ is the projection onto $\mathcal{X}$.

These safeguards address penalty-dominated problems, in which a surrogate trained on few samples can predict the robust optima far from the data, where the failure penalty is not yet resolved. They keep the search where the surrogate is informed. Without a reference design, LA-BOUU uses LHS initialization, $x_a=x_{k-1}^*$, and no trust region.

\subsection{Stopping criterion and final design}
\label{subsec:stopping}

The loop stops when the budget $N_{\max}$ is reached or, optionally, when the relative change $\|x_k^*-x_{k-1}^*\|_2/(\|x_{k-1}^*\|_2+\epsilon)$ falls below $\tau_x$ after a minimum number of evaluations. All comparisons in Section~\ref{sec:results} use fixed budgets ($\tau_x=0$). The method returns the final surrogate robust minimizer $x_K^*$, which requires no additional expensive evaluations.

\begin{algorithm}[t]
\caption{Look-Ahead Bayesian optimization under uncertainty (LA-BOUU)}
\label{alg:single_loop_bo_ouu}
\begin{algorithmic}[1]
\Require $\mathcal{X}$, $\mathcal{U}$, $\rho$; weight $\alpha$; budget $N_{\max}$; initial size $N_0$; nodes $\{(u_j,w_j)\}_{j=1}^{N_u}$
% ; settings $N_c,K,M$; optional $x_{\mathrm{ref}}$, $\Delta_{\mathrm{opt}}$, $\Delta_{\mathrm{acq}}$, $\gamma$
\State Draw $N_0$ initial points in $\mathcal{Z}$ ; evaluate $\mathcal{F}$; form $\mathcal{D}$
\While{$|\mathcal{D}| < N_{\max}$}
  \State Fit the GP surrogate to $\mathcal{D}$ \Comment{Section~\ref{subsec:surrogate}}
  \State $(x^*,v) \leftarrow$ quasi-Newton on $\tilde{J}$ from the anchor $x_a$ \Comment{Eqs.~\eqref{eq:surrogate_robust_objective}--\eqref{eq:surrogate_robust_optimum}}

  % \If{$x_{\mathrm{ref}}$ given \textbf{and} $\|x^*-x_{\mathrm{ref}}\|_2>\Delta_{\mathrm{opt}}$}
  %   \State $x^*\leftarrow x_{\mathrm{ref}}$, \ $v\leftarrow\tilde{J}(x_{\mathrm{ref}})$
  % \EndIf
  
  \State $\mathcal{C}\leftarrow$ $N_c$ LHS points in $\mathcal{Z}$; keep the top $K$ by EI \Comment{Eq.~\eqref{eq:ei_standard}}
  \For{each retained $z$}
    \State Draw $y^{(1)},\dots,y^{(M)}$; refit on $\mathcal{D}\cup\{(z,y^{(m)})\}$; $v^{(m)}\leftarrow\tilde{J}^{(m)}(x^*)$
    \State $\widehat{\mathrm{REI}}(z)\leftarrow\frac{1}{M}\sum_m\max(v-v^{(m)},0)$ \Comment{Eq.~\eqref{eq:acq_estimate}}
  \EndFor
  \State $(x,u)\leftarrow\arg\max_z\widehat{\mathrm{REI}}(z)$
  % \If{$x_{\mathrm{ref}}$ given \textbf{and} $\|x-x_{\mathrm{ref}}\|_2>\Delta_{\mathrm{acq}}$}
  %   \State $x\leftarrow\Pi_{\mathcal{X}}\big(x_{\mathrm{ref}}+\gamma(x-x_{\mathrm{ref}})\big)$
  % \EndIf
  \State $y \leftarrow \mathcal{F}(x,u)$; \ $\mathcal{D}\leftarrow\mathcal{D}\cup\{((x,u),y)\}$
\EndWhile
\State \Return $x^*$ from a final surrogate fit
\end{algorithmic}
\end{algorithm}

\section{Numerical results}
\label{sec:results}
We evaluate the proposed LA-BOUU on two problems: a scalable analytical benchmark with an exact robust optimum (Section~\ref{sec:analytical}), and an MDOUU problem based on aerostructural wing design (Section~\ref{sec:wing12}). The proposed method is compared with two baseline methods. The first is the standard double-loop method, which minimizes Eq.~\eqref{eq:robust_objective} with sequential least-squares programming (SLSQP) and forward-difference gradients and computes $J$ by Gauss--Legendre quadrature on the true model. The second is a standard Surrogate-OUU method, which uses the same GP surrogate, uncertainty nodes, and robust-optimization solver as LA-BOUU but selects each new sample by maximin space-filling in the joint space. The two surrogate-based methods therefore differ only in how samples are chosen. Unless stated otherwise, both return the final surrogate robust minimizer $x_K^*$ after a fixed budget of $N_{\max}$ evaluations.

\subsection{Analytical benchmark}\label{sec:analytical}
The benchmark has $n$ design variables $x\in[0,1]^n$ and $n$ independent uniform uncertain inputs $U\sim\mathcal{U}([-1,1]^n)$, each paired with one design variable:
\begin{equation}
\mathcal{F}(x,u)=\sum_{i=1}^{n}\Big[g(x_i)+\tfrac{1}{30}\Big]
+\sqrt{n}\sum_{i=1}^{n}\Big[\tfrac{1}{2}\,u_i\,(x_i-0.7)^2+0.1\big(u_i^2-\tfrac{1}{3}\big)\Big],
\label{eq:analytical_F}
\end{equation}
with $g(x)=(x-0.3)^2+0.2\sin(6x)$ and $\alpha=1$. Every uncertain input affects the response, and the factor $\sqrt{n}$ keeps the mean and standard deviation of $\mathcal{F}$ of the same order for all $n$. The moments of $\mathcal{F}$ are available in closed form, and the robust optimum is known exactly.
Accuracy is measured by the relative optimality gap $(J(x)-J_{\mathrm{ref}})/J_{\mathrm{ref}}$ of the current design, evaluated with the closed-form $J$, and cost by the number of evaluations of $\mathcal{F}$.

\subsubsection{One-dimensional demonstration}

\begin{figure}[!tbp]
  \centering
  \includegraphics[width=\linewidth]{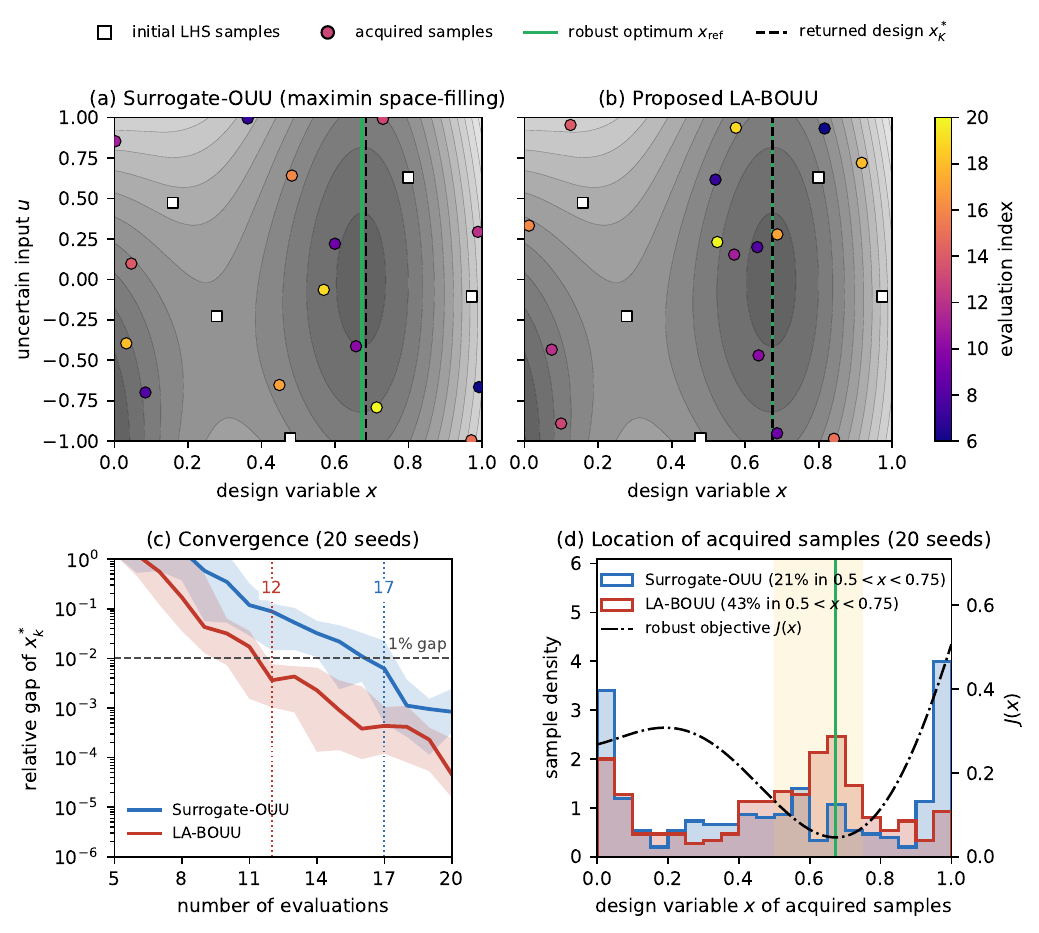}
  \caption{One-dimensional demonstration ($n=1$, $N_{\max}=20$). (a,b) Samples of one run on contours of $\mathcal{F}(x,u)$. (c) Relative gap of $x_k^*$ versus evaluations (median and interquartile range over 20 seeds). (d) Acquired samples in $x$ over 20 seeds, with $J(x)$ on the right axis.}
  \label{fig:1d}
\end{figure}

We first visualize and demonstrate how the LA-BOUU method searches the joint design-uncertainty space in the 1D case. 
For $n=1$, both surrogate methods start from the same five LHS samples and acquire 15 more, and $\tilde{J}_k$ is computed with eight Gauss--Legendre nodes. The double loop uses five quadrature nodes and starts from the domain centre $x=0.5$. Figure~\ref{fig:1d} and Table~\ref{tab:1d_comparison} summarize the results.

The two surrogate methods differ in where they sample (Fig.~\ref{fig:1d}a,b,d). Maximin sampling fills the joint domain and places many points at the bounds $x=0$ and $x=1$, far from the robust optimum; over 20 seeds, 21\% of its acquired samples lie in $0.5<x<0.75$. In contrast, LA-BOUU places 43\% of its samples in this interval, spread over the full range of $u$, which is what is needed to estimate both the mean and the variance of $\mathcal{F}$ near the optimum. It still samples the second basin of $J$ near $x=0$, where an observation could change the estimated robust optimum.

The LA-BOUU method needs fewer evaluations for the same accuracy because its samples are more informative about the robust optimum~(Fig.~\ref{fig:1d}c). Its robust minimizer reaches and stays within a 1\% gap after a median of 12 evaluations, against 17 for Surrogate-OUU and 40 for the double loop, and its median gap after 20 evaluations is 18 times smaller than that of Surrogate-OUU.

\begin{table}[t]
  \centering
  \caption{One-dimensional demonstration. Surrogate methods: medians over 20 seeds, with the number of seeds that reach a 1\% gap. The double loop is deterministic and is run once.}
  \label{tab:1d_comparison}
  \small
  \begin{tabular}{@{}lccc@{}}
    \toprule
    Method & Evaluations & Final gap & Evaluations to 1\% gap \\
    \midrule
    Double-loop OUU & 65 (converged) & $<10^{-6}$ & 40 \\
    Surrogate-OUU & 20 & $8.4\times10^{-4}$ & 17 (19/20) \\
    LA-BOUU & 20 & $4.6\times10^{-5}$ & \textbf{12} (20/20) \\
    \bottomrule
  \end{tabular}
\end{table}

\subsubsection{Scaling with dimension}

The scaling study solves Eq.~\eqref{eq:analytical_F} for $n\in\{1,2,3,4,6,8,10\}$, i.e.\ joint dimensions $2n$ from 2 to 20. The surrogate methods use a budget $N_{\max}=120n$ (60 evaluations per joint dimension), and 10 seeds, up to $n=8$. The double-loop method uses a $3^n$-node tensor-product Gauss--Legendre rule, which is exact for Eq.~\eqref{eq:analytical_F}. For each run, we record the number of evaluations after which the gap of the current design stays below a given tolerance.

\begin{figure}[!tbp]
  \centering
  \includegraphics[width=\linewidth]{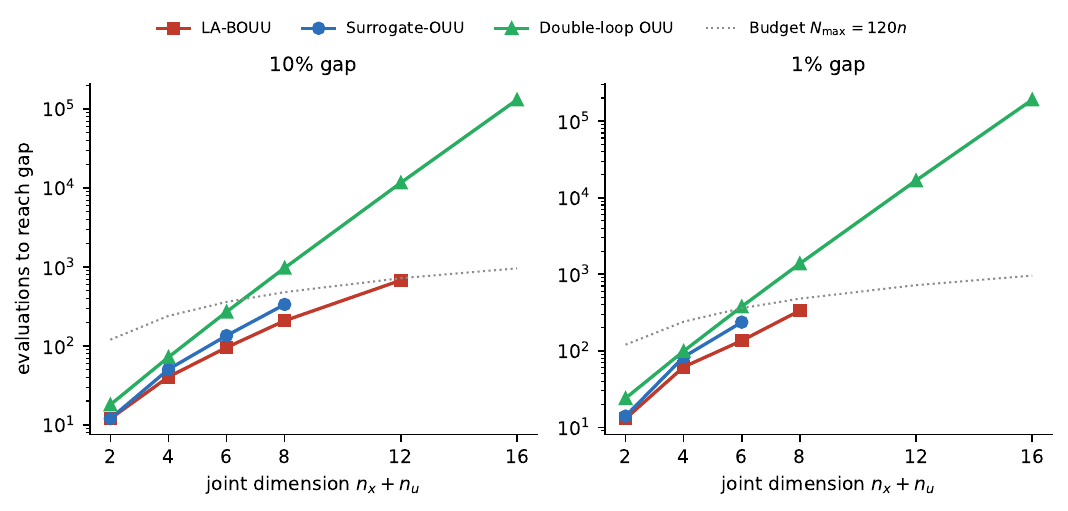}
  \caption{Scaling study: number of model evaluations after which the relative gap stays below 10\% (left) and 1\% (right), versus joint dimension (median over 10 seeds for the surrogate methods).}
  \label{fig:scaling_evals}
\end{figure}

\begin{figure}[!tbp]
  \centering
  \includegraphics[width=\linewidth]{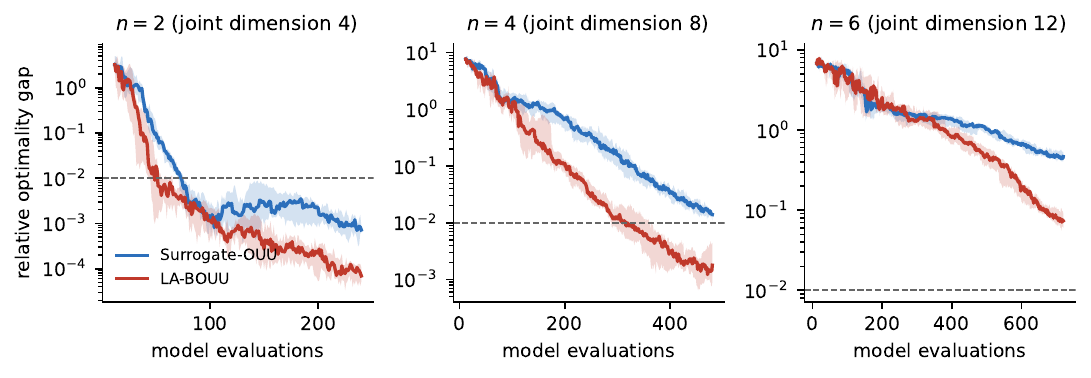}
  \caption{Relative gap of the current surrogate robust minimizer $x_k^*$ versus the number of evaluations for $n=2$, 4, and 6 ($N_{\max}=120n$). Lines show the median and bands the interquartile range over 10 seeds; the dashed line marks a 1\% gap.}
  \label{fig:scaling_convergence}
\end{figure}

\begin{table}[t]
\centering
\caption{Scaling study: evaluations to reach a 1\% gap and final gap at $N_{\max}$. Surrogate methods: median over 10 seeds (seeds reaching 1\% in parentheses); ``---'': not reached by the median run.}
\label{tab:scaling_evals}
\small
\setlength{\tabcolsep}{2.5pt}
\begin{tabular}{@{}rrrrrcc@{}}
\toprule
 & & \multicolumn{3}{c}{Evaluations to 1\% gap} & \multicolumn{2}{c}{Final gap} \\
\cmidrule(lr){3-5}\cmidrule(l){6-7}
$2n$ & $N_{\max}$ & LA-BOUU & Surrogate-OUU & Double loop & LA-BOUU & Surrogate-OUU \\
\midrule
2 & 120 & 13 (10/10) & 14 (10/10) & 24 & $9.5\times10^{-6}$ & $9.8\times10^{-6}$ \\
4 & 240 & 62 (10/10) & 83 (10/10) & 99 & $6.9\times10^{-5}$ & $7.2\times10^{-4}$ \\
6 & 360 & 136 (10/10) & 236 (10/10) & 378 & $2.3\times10^{-3}$ & $1.5\times10^{-3}$ \\
8 & 480 & \textbf{335} (10/10) & --- (1/10) & 1{,}377 & $1.8\times10^{-3}$ & $1.4\times10^{-2}$ \\
12 & 720 & --- (0/10) & --- (0/10) & 16{,}767 & $7.4\times10^{-2}$ & $0.47$ \\
16 & 960 & --- (0/10) & --- (0/10) & 190{,}269 & $0.70$ & $1.22$ \\
\bottomrule
\end{tabular}
\end{table}

Figure~\ref{fig:scaling_evals} and Table~\ref{tab:scaling_evals} compare the number of evaluations each method needs to reach the same accuracy. Up to eight joint dimensions, LA-BOUU reaches a 1\% gap in every seed and needs the fewest evaluations. Its advantage over Surrogate-OUU grows with dimension. The two methods need 13 and 14 evaluations at $2n=2$, where the twelve initial samples already resolve the response, and 136 and 236 at $2n=6$; at $2n=8$, LA-BOUU needs 335 evaluations, whereas Surrogate-OUU reaches a 1\% gap in only one of ten seeds within 480 evaluations. Since the two methods share the surrogate and the OUU solver, the difference is due to the acquisition strategy. Figure~\ref{fig:scaling_convergence} shows how it arises: the gaps are similar during the first evaluations, while the surrogate is coarse, and separate once the acquisition concentrates samples near the robust optimum, whereas space-filling sampling spreads the budget over a joint domain that grows rapidly with dimension. Once both methods are well below 1\%, the final gaps are comparable; at $2n=6$, that of Surrogate-OUU is slightly lower.

On the other side, the double-loop OUU method computes $J$ exactly and converges to the global optimum for every $n$, but each robust evaluation requires $3^n$ model evaluations, so its cost grows exponentially with dimension, to $2.1\times10^6$ evaluations at $2n=20$. Already at low dimension it needs 1.8 to 4.1 times more evaluations than LA-BOUU to reach a 1\% gap, so LA-BOUU is preferable in low- to moderate-dimensional problems when the evaluation budget is limited.

Beyond eight joint dimensions, neither surrogate method reaches a 1\% gap within the budget; at $2n=16$, the median final gaps are 70\% for LA-BOUU and 122\% for Surrogate-OUU. This is a limitation shared by surrogate-based OUU methods: with a few hundred samples, the GP cannot represent $\mathcal{F}$ accurately over a high-dimensional joint space, and the robust optimum of an inaccurate surrogate can be far from the true one. The LA-BOUU method mitigates this by concentrating samples near the robust optimum, which keeps its final gap well below that of Surrogate-OUU, but it cannot remove it. Higher-dimensional problems therefore need larger budgets or prior information to find the true optimum.

\subsection{Aerostructural wing design}\label{sec:wing12}

\begin{table}[t]
\centering
\caption{Aerostructural wing MDOUU formulation with flight-condition and payload uncertainty (12D+3U).}
\label{tab:oas12_mdouu}
\small
\begin{tabular}{@{}p{2.3cm}p{3.6cm}lc@{}}
\toprule
 & Description & Range (units) & Quantity \\
\midrule
Objective & Robust penalized fuel burn & $J(x)=\mu_{\mathcal{F}}+\sigma_{\mathcal{F}}$ & 1\\
& & $\mathcal{F}=m_{\mathrm{fuel}}+\rho_{\mathrm{fail}}\max(0,g_{\mathrm{fail}})^2$ & \\
\midrule
Design variables & Wing twist control points & $\boldsymbol{\theta}_{\mathrm{cp}}\in[-10,15]$ (deg) & 7 \\
& Spar thickness control points & $\mathbf{t}_{\mathrm{cp}}\in[0.01,0.5]$ (m) & 5 \\
\midrule
Random variables & Cruise altitude & $\mathcal{U}(27{,}000,\,43{,}000)$ (ft) & 1 \\
& Cruise Mach number & $\mathcal{U}(0.76,\,0.92)$ & 1 \\
& Weight excluding wing structure and fuel, $W_0$ & $\mathcal{U}(84{,}000,\,156{,}000)$ (kg) & 1 \\
\bottomrule
\end{tabular}
\end{table}

\begin{figure}[!tbp]
  \centering
  \includegraphics[width=\linewidth]{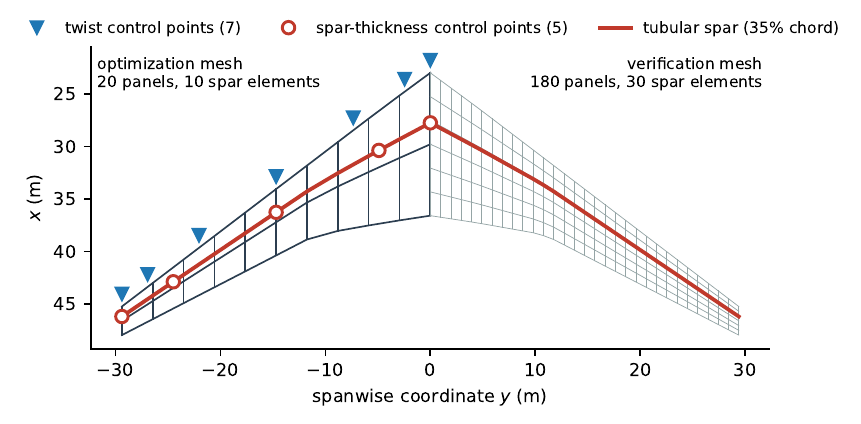}
  \caption{Wing problem: CRM planform with the optimization (left) and finest (right) meshes, the spar, and the control-point stations.}
  \label{fig:oas12_model}
\end{figure}

\begin{figure}[!tbp]
  \centering
  \includegraphics[width=0.85\linewidth]{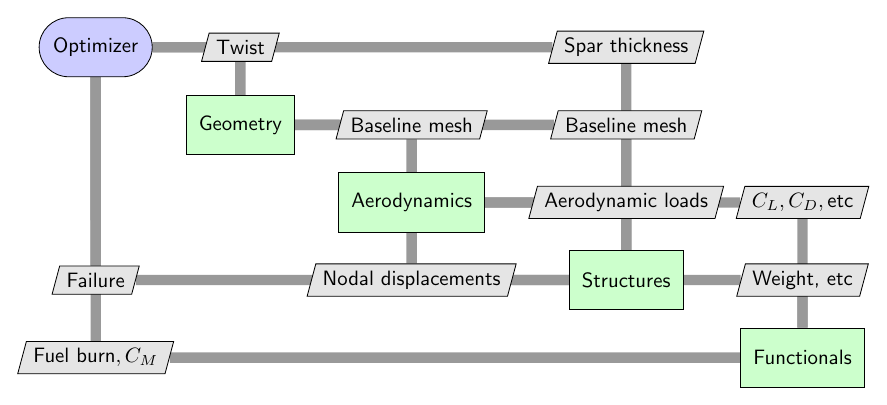}
  \caption{Extended design structure matrix (XDSM) of the aerostructural analysis~\cite{jasa2018open}.}
  \label{fig:oas_xdsm}
\end{figure}

The second test problem is the aerostructural design of the NASA Common Research Model (CRM) wing under uncertainty, adapted from the examples in OpenAeroStruct~\cite{jasa2018open} (Table~\ref{tab:oas12_mdouu} and Figs.~\ref{fig:oas12_model} and~\ref{fig:oas_xdsm}). A vortex-lattice aerodynamic model and a tubular-spar finite-element model of the flexible wing exchange loads and displacements, and the angle of attack is trimmed so that lift balances the realized weight. The design variables are seven twist and five spar-thickness B-spline control points; the uncertain inputs are the cruise altitude, the Mach number, and the weight excluding wing structure and fuel, $W_0$. To obtain an unconstrained problem, the penalized objective is the cruise fuel burn plus a quadratic penalty on structural failure,
\begin{equation}
\mathcal{F}(x,u)=m_{\mathrm{fuel}}(x,u)+\rho_{\mathrm{fail}}\max\!\big(0,g_{\mathrm{fail}}(x,u)\big)^2,
\label{eq:oas_penalized_fuel}
\end{equation}
where $g_{\mathrm{fail}}$ aggregates the spar von Mises stresses relative to $\sigma_{\mathrm{allow}}=200$~MPa ($g_{\mathrm{fail}}\le0$: feasible) and $\rho_{\mathrm{fail}}=10^7$. The optimization uses the coarse mesh of Fig.~\ref{fig:oas12_model}; the designs are verified on finer meshes.

\begin{figure}[!tbp]
  \centering
  \includegraphics[width=\linewidth]{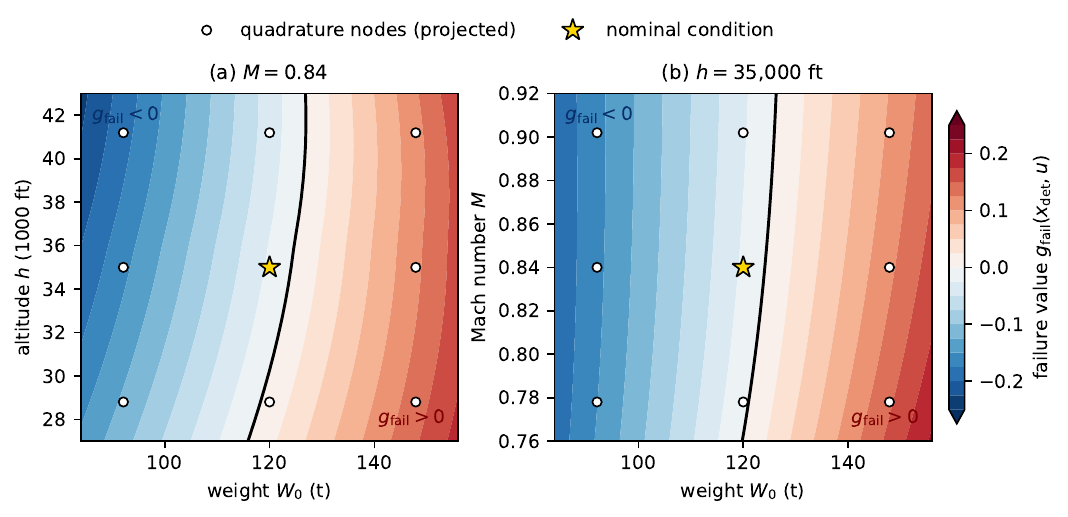}
  \caption{Wing problem: failure value of $x_{\mathrm{det}}$ over two slices of the uncertain inputs, with the failure boundary (black) and the projected quadrature nodes.}
  \label{fig:oas12_failmap}
\end{figure}

A deterministic MDO at the nominal inputs requires 91 evaluations and gives $x_{\mathrm{det}}$, with a nominal fuel burn of $92{,}026$~kg and a nearly active failure constraint ($g_{\mathrm{fail}}=-0.020$). Its failure boundary lies just above the nominal weight (Fig.~\ref{fig:oas12_failmap}), so $x_{\mathrm{det}}$ fails over almost half of each slice, and its robust objective, $J(x_{\mathrm{det}})=227{,}121$~kg, is more than twice its nominal fuel burn.

The double-loop method starts from $x_{\mathrm{det}}$, estimates $J$ with a $3\times3\times3$ Gauss--Legendre rule, and runs for 8{,}000 evaluations; its final design is taken as the robust optimum. Both LA-BOUU and Surrogate-OUU share the GP, $N_u=40$ Monte Carlo nodes, and a budget of 200 evaluations, and are run with five seeds in two settings; in both, the two methods differ only in the acquisition. In the first, both start from the same twelve LHS samples. In the second, both use $x_{\mathrm{det}}$ as the reference design (Section~\ref{subsec:reference_anchored}), which supplies the five initial samples and keeps the new samples near $x_{\mathrm{det}}$. With at most 200 samples in 15 dimensions, the surrogate robust minimizer is unreliable, so we report the best design sampled so far, scored with the 27-node quadrature; these scoring evaluations and the 91 evaluations for $x_{\mathrm{det}}$ are not counted.

\begin{figure}[!tbp]
  \centering
  \includegraphics[width=\linewidth]{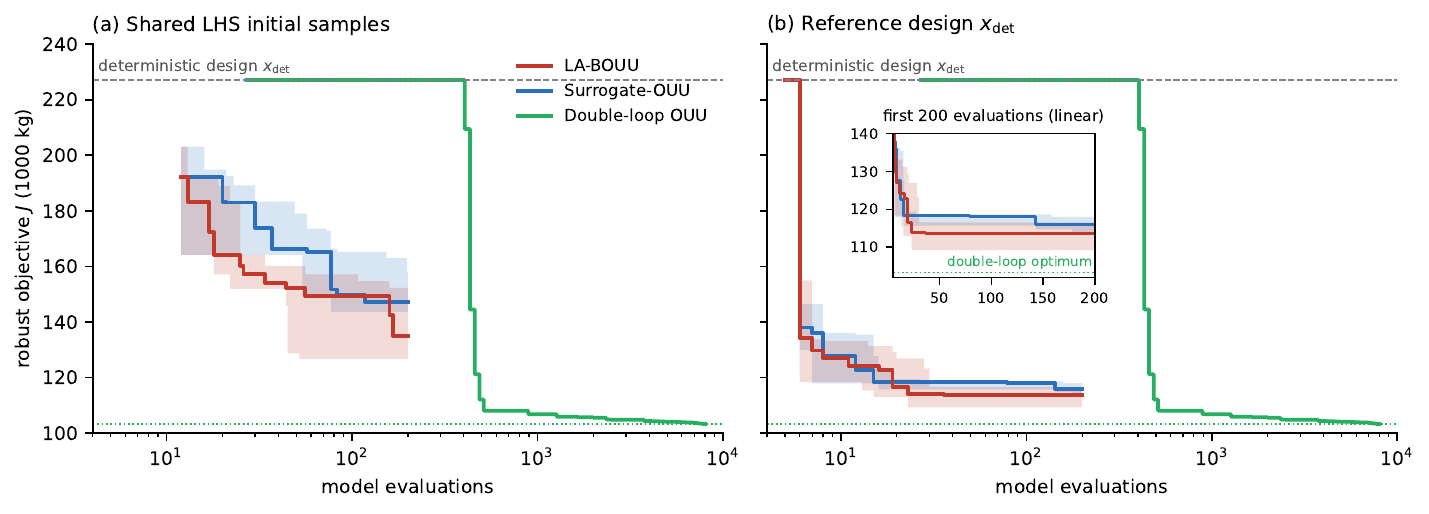}
  \caption{Wing problem: $J$ of the best sampled design versus model evaluations (median and range over five seeds; double loop: one run from $x_{\mathrm{det}}$). (a) Both surrogate methods start from the same twelve LHS samples. (b) Both use $x_{\mathrm{det}}$ as the reference design and share its five initial samples; inset: first 200 evaluations on a linear scale.}
  \label{fig:oas12_convergence}
\end{figure}

Figure~\ref{fig:oas12_convergence} compares the cost of the methods. The double loop first improves on $x_{\mathrm{det}}$ only after 405 evaluations, since one forward-difference gradient in twelve dimensions costs 351 evaluations, and converges to $J=103{,}360$~kg. Without prior information (Fig.~\ref{fig:oas12_convergence}a), both surrogate methods improve on $x_{\mathrm{det}}$ from their initial samples onward, and LA-BOUU improves faster: after 36 evaluations, its median best design has $J=153{,}982$~kg, 32\% below $J(x_{\mathrm{det}})$, against $173{,}737$~kg for Surrogate-OUU, and the double loop needs 12 times more evaluations to match it. The designs found are meaningful: all are feasible at every quadrature node, whereas $x_{\mathrm{det}}$ fails at nodes carrying 40\% of the quadrature weight. They are, however, conservative, and after 200 evaluations remain 31\% (LA-BOUU) and 42\% (Surrogate-OUU) above the double-loop optimum, because 200 samples do not resolve the small region of low $J$ in the 15-dimensional joint space.

A reference design closes most of this gap (Fig.~\ref{fig:oas12_convergence}b). The first acquired sample already removes much of the failure penalty, and both methods come within 15\% of the double-loop optimum after a median of 15 to 19 evaluations. The LA-BOUU method then continues to improve, whereas Surrogate-OUU stagnates. After 36 evaluations, the median best design of LA-BOUU has $J=113{,}711$~kg, 50\% below $J(x_{\mathrm{det}})$ and 10\% above the double loop, which needs 13 times more evaluations to reach this value; Surrogate-OUU is 14.5\% above the double loop at this point and 12.2\% above it after 200 evaluations. Neither method reaches the double-loop optimum, whose strong washout (tip twist $-10^\circ$) lies outside the region allowed by the safeguards. In both settings, the two surrogate methods share everything except the acquisition, so the advantage of LA-BOUU is due to the look-ahead acquisition, which concentrates the samples where they change the estimated robust objective.

\begin{figure}[!tbp]
  \centering
  \includegraphics[width=\linewidth]{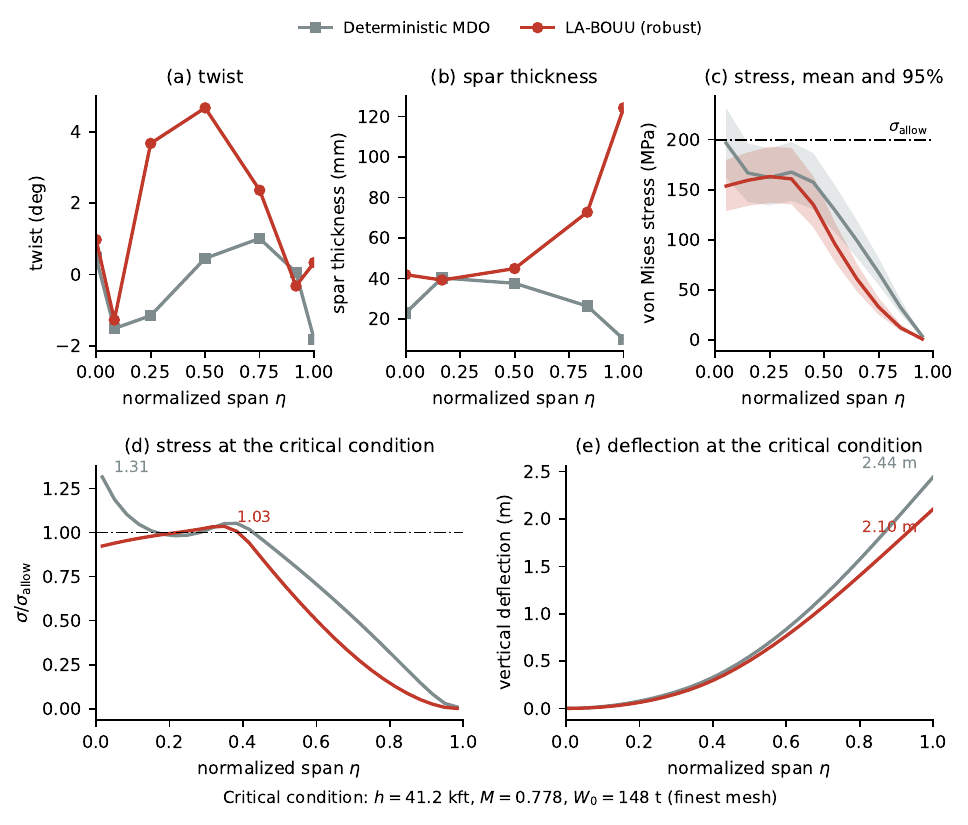}
  \caption{Wing problem: deterministic MDO design and robust design of LA-BOUU with reference design $x_{\mathrm{det}}$ (median seed, found after 36 evaluations). (a,b) Twist and spar-thickness control points. (c) Spanwise von Mises stress on the optimization mesh: Monte Carlo mean and 95\% interval over 200 samples of $U$. (d,e) Spanwise von Mises stress relative to $\sigma_{\mathrm{allow}}$ and vertical deflection on the finest mesh at the most demanding quadrature condition.}
  \label{fig:oas12_solution}
\end{figure}

\begin{table}[t]
\centering
\caption{Wing problem: deterministic and robust designs (LA-BOUU with reference design, median seed) on the optimization mesh. Samples above $\sigma_{\mathrm{allow}}$ are counted over 200 Monte Carlo samples.}
\label{tab:oas12_results}
\small
\begin{tabular}{@{}lrr@{}}
\toprule
Quantity & Det.\ MDO $x_{\mathrm{det}}$ & LA-BOUU \\
\midrule
Model evaluations & 91 & $91+36$ \\
$J$ (kg) & 227{,}121 & 113{,}711 \\
$\mu_{\mathcal{F}}$ / $\sigma_{\mathcal{F}}$ (kg) & 140{,}370 / 86{,}752 & 103{,}285 / 10{,}426 \\
Nominal fuel burn (kg) & 92{,}026 & 100{,}794 \\
Nominal $g_{\mathrm{fail}}$ & $-0.020$ & $-0.184$ \\
Samples above $\sigma_{\mathrm{allow}}$ & 46\% & 1\% \\
\bottomrule
\end{tabular}
\end{table}

Figure~\ref{fig:oas12_solution} and Table~\ref{tab:oas12_results} compare the robust design of LA-BOUU with the reference design and $x_{\mathrm{det}}$, whose spar is overstressed near the root at heavier off-nominal conditions in 46\% of the Monte Carlo samples. The robust design has a thicker inboard spar, which lowers the root stress (Fig.~\ref{fig:oas12_solution}c), increases the nominal failure margin from $-0.020$ to $-0.184$, and reduces the standard deviation of $\mathcal{F}$ by 88\%, at the cost of a 9.5\% higher nominal fuel burn. Its irregular twist and outboard thickness reflect a sampled rather than a converged design; the double-loop optimum, with a 9\% lower $J$, unloads the outer wing by washout instead.

\paragraph{Mesh refinement}
On two finer meshes with up to 180 panels and 30 spar elements per half span, the robust design changes little: its $J$ increases by 5.2\%, and it can be trimmed at all quadrature nodes. The deterministic design becomes infeasible at the nominal condition, and its $J$ rises to $654{,}781$~kg, with 70\% of the samples overstressed. At a heavy, high-altitude, low-Mach condition (Fig.~\ref{fig:oas12_solution}d,e), the root stress reaches $1.31\,\sigma_{\mathrm{allow}}$ in the deterministic spar and $1.03\,\sigma_{\mathrm{allow}}$ in the stiffer robust spar. The margin of the robust design thus also absorbs most of the discretization error that moves the deterministic optimum across the failure boundary.

In summary, a deterministic optimum on the failure boundary performs poorly under uncertainty. The double-loop method finds the robust optimum, but needs hundreds of evaluations to improve on $x_{\mathrm{det}}$ and thousands to converge. The surrogate methods find feasible robust designs within a few tens of evaluations, and with the same initial samples, LA-BOUU finds better designs than Surrogate-OUU, with or without a reference design. Without prior information, these designs are conservative and remain at least 30\% above the robust optimum after 200 evaluations; with the deterministic optimum as reference, LA-BOUU comes within 10\% of it after a median of 36 evaluations, 13 times fewer than the double loop, with a design that remains robust on finer meshes. The proposed LA-BOUU method is therefore the most efficient of the three methods when only a few tens of evaluations are affordable, whereas the double loop is preferable when its cost is acceptable.

\section{Conclusion}
\label{sec:conclusion}

This paper addressed the main cost of multidisciplinary design optimization under uncertainty (MDOUU): the uncertainty quantification repeated at every iteration of a double-loop method. The proposed single-loop framework, look-ahead Bayesian optimization under uncertainty (LA-BOUU), learns a Gaussian process surrogate in the joint space of design variables and uncertain inputs, minimizes the robust objective on the surrogate, and selects each new evaluation by how much it is expected to reduce the surrogate robust optimum. Each iteration costs one model evaluation, and no uncertainty propagation is performed on the expensive model.

On a scalable analytical benchmark, LA-BOUU reached and remained within 1\% of the robust optimum with significantly fewer evaluations than space-filling surrogate-based OUU and with 1.8 to 4.1 times fewer than a double-loop method. Since the two surrogate methods differ only in how samples are chosen, this gain is due to the acquisition strategy. On a NASA CRM wing problem with twelve design variables and three uncertain inputs, the deterministic optimum fails at off-nominal conditions, and the double loop needed about 400 evaluations before improving on it. From the same Latin hypercube samples, LA-BOUU found feasible robust designs faster than space-filling surrogate-based OUU. With the deterministic optimum as the reference design, it came within 10\% of the double-loop optimum after a median of 36 evaluations, 13 times fewer than the double loop, and its design remained robust on refined meshes. The proposed LA-BOUU method is therefore an efficient choice for MDOUU problems in which only a few tens to hundreds of high-fidelity evaluations are affordable.

Despite these promising results, the current framework has two main limitations. First, its scalability to high-dimensional problems, particularly those involving more than approximately 15 combined design and uncertain input dimensions, remains challenging due to the limitations of conventional Gaussian process models in high-dimensional spaces and with large training datasets. Second, the current formulation focuses on unconstrained robust optimization and does not explicitly accommodate robust or reliability-based constraints, which are essential in many practical engineering design applications.

Future work will focus on extending the scalability and applicability of LA-BOUU in two directions. First, dimension-reduction techniques will be incorporated to identify low-dimensional representations of the design and uncertainty spaces, thereby improving the efficiency of surrogate construction and acquisition optimization for high-dimensional MDOUU problems. Second, the framework will be extended to constrained MDOUU by developing acquisition functions that balance improvement in the robust objective with the satisfaction of equality, inequality, and reliability-based constraints. These extensions will enable the application of LA-BOUU to larger-scale, constrained multidisciplinary engineering design problems under uncertainty.

%% ---------------------------------------------------------------------------
%% End matter required by Aerospace Science and Technology
%% ---------------------------------------------------------------------------

\section*{CRediT authorship contribution statement}
% TODO: confirm roles with co-authors (https://credit.niso.org/).
\textbf{Bingran Wang:} Conceptualization, Methodology, Software, Investigation, Visualization, Writing -- original draft.
\textbf{Dongjin Lee:} Conceptualization, Methodology, Writing -- review \& editing.
\textbf{Gyeolhee Lee:} Validation, Writing -- review \& editing.

\section*{Declaration of competing interest}
The authors declare that they have no known competing financial interests or personal relationships that could have appeared to influence the work reported in this paper.

\section*{Funding}
% TODO: list grants, or keep the sentence below if there is no specific funding.
This research did not receive any specific grant from funding agencies in the public, commercial, or not-for-profit sectors.

\section*{Declaration of generative AI and AI-assisted technologies in the manuscript preparation process}
During the preparation of this work the authors used Cursor in order to plot numerical results, improve writing quality, and fix implementation bugs. After using this tool/service, the authors reviewed and edited the content as needed and take full responsibility for the content of the published article.

\section*{Data availability}
The code and data supporting the findings of this study is available at  \url{https://github.com/RADO-Lab-USyd/la-bouu}.

\section*{Acknowledgements}
% TODO: add acknowledgements or remove this section.

\bibliographystyle{elsarticle-num}
\bibliography{bibliography}

\end{document}